\documentclass[11pt]{article}

\usepackage[preprint]{acl}

\usepackage{times}
\usepackage{latexsym}
\usepackage[T1]{fontenc}
\usepackage[utf8]{inputenc}
\usepackage[stretch=25,shrink=25]{microtype}
\usepackage{inconsolata}

\usepackage{amsmath,amssymb,amsthm}
\usepackage{booktabs,array}
\usepackage{multirow}
\usepackage{graphicx}
\usepackage{xcolor}
\usepackage{enumitem}
\usepackage{url}
\usepackage{float}
\newtheorem{proposition}{Proposition}

\title{Uncertainty Quantification is a Means, Not an End: \\
Evaluating and Enhancing Intervention Utility in Large Language~Models}

\author{%
  \normalfont\small
  \begin{tabular}{@{}c@{}}
    \large\bfseries\strut Guanran Luo\textsuperscript{1}, Yanhao Chen\textsuperscript{2},
    Chenxiao Lin\textsuperscript{5}, Wentao Qiu\textsuperscript{1},\\
    \large\bfseries\strut Zhongquan Jian\textsuperscript{5}, Meihong Wang\textsuperscript{1,}\hyperlink{Hfootnote.1}{\textsuperscript{*}},
    Qingqiang Wu\textsuperscript{1,2,3,4,}\thanks{\protect\hypertarget{Hfootnote.1}{}\enspace Corresponding authors.}\\
    \textsuperscript{1}School of Informatics, Xiamen University \quad
    \textsuperscript{2}School of Film, Xiamen University\\
    \textsuperscript{3}Key Laboratory of Digital Protection and Intelligent Processing of Intangible Cultural Heritage of\\
    Fujian and Taiwan, Ministry of Culture and Tourism, Xiamen University\\
    \textsuperscript{4}Institute of Artificial Intelligence, Xiamen University\\
    \textsuperscript{5}School of Computer and Data Science, Minjiang University\\
    \texttt{luoguanran@stu.xmu.edu.cn, wuqq@xmu.edu.cn}
  \end{tabular}%
}
\hypersetup{
  pdftitle={Uncertainty Quantification is a Means, Not an End: Evaluating and Enhancing Intervention Utility in Large Language Models},
  pdfauthor={Guanran Luo, Yanhao Chen, Chenxiao Lin, Wentao Qiu, Zhongquan Jian, Meihong Wang, Qingqiang Wu}
}

\begin{document}
\maketitle

\begin{abstract}
Uncertainty estimates can flag unreliable LLM answers, yet leave open what should happen next: fix a slip through self-review, consult a stronger model for missing knowledge, or abstain when the input is underspecified. We show that scalar error probability alone does not separate these cases. Among high-risk drafts, local revision repairs 23.9\% of errors without input-ambiguity or missing-context flags, but only 3.7\% when such input risks are present---showing that knowing \emph{why} an answer is risky helps determine which action will pay off. To evaluate uncertainty estimates by downstream impact, we formalize \textbf{intervention utility} as the cost-adjusted change in answer quality from draft to final response, and propose \textbf{CaRI} (Calibration-Aware Risk Intervention), which pairs input and answer risks to choose among keeping, revising, escalating, and abstaining. Across four generators and six benchmarks, CaRI reaches 5.48 net gain per 100 questions under full cost accounting at a 12.6\% escalation rate, positive on every benchmark. Over error probability alone, identifying risk sources adds 4.85 net units, and CaRI beats the strongest net-gain baseline RouteLLM by 4.30~units.
\end{abstract}

\section{Introduction}
\label{sec:intro}

\begin{figure}[t]
\centering
\includegraphics[width=.965\columnwidth]{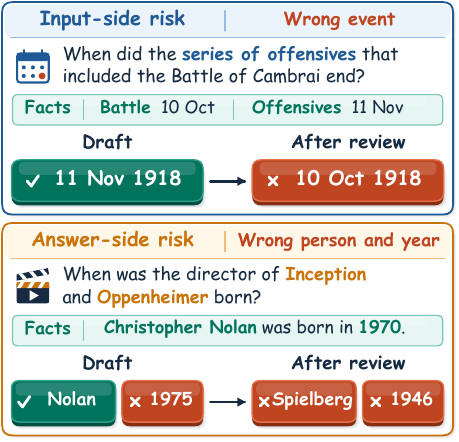}
\caption{Self-review replaces a correct date with the end date of a single battle (HotpotQA, top). In the second example, it changes the correct director but leaves the birth year wrong~(bottom).}
\label{fig:motivation}
\end{figure}

Large language models (LLMs) are increasingly used in healthcare, finance, and law, yet produce fluent, confident errors that threaten safe deployment \citep{ji2023survey,huang2025survey}. To catch such errors, uncertainty quantification (UQ) flags unreliable responses \citep{kadavath2022mostly,kuhn2023semantic,farquhar2024semantic} and is assessed by error-detection AUROC and risk--coverage \citep{geifman2017selective,kamath2020selective}. Yet flagging an answer is only half the pipeline:

\begin{quote}
\centering\itshape
Uncertainty Quantification is a Means, Not an End.\\
\textbf{What should happen next?}
\end{quote}

Acting naively on a flag can backfire. Self-review \citep{madaan2023selfrefine,dhuliawala2024cove} can corrupt valid answers or compound errors \citep{huang2024cannot,tyen2024cannotfind,zhang2026when}. In Figure~\ref{fig:motivation} (top), a draft correctly dates the end of a series of offensives to \mbox{11 November 1918}, but self-review overwrites it with 10~October, when the Battle of Cambrai ended. In the bottom example, the draft identifies Christopher Nolan with the wrong birth year; self-review swaps Nolan for Spielberg while keeping the year wrong. Blanket abstention \citep{kamath2020selective,feng2024abstain} avoids the second error but discards the first valid date. Equally risky drafts can thus require different responses---revision for local slips, escalation to a stronger model for missing knowledge, or abstention when the input itself is underspecified.

We formalize \textbf{intervention utility} as the net quality change from draft to final response after intervention costs, paired with a cost-adjusted, base-rate-invariant balanced gain $S$. Building on this view, we propose \textbf{CaRI} (Calibration-Aware Risk Intervention), a lightweight controller over frozen LLMs and a frozen encoder. CaRI screens low-risk drafts, requests at most one risk-guided edit, and combines calibrated input and answer risk profiles to keep, revise, escalate, or abstain without escalation~labels.

Across four open-weight generators and six benchmarks, CaRI is the only method with positive net gain on all six datasets. Charging escalation, local revision, and verification costs in a unified utility scale, it earns 5.48 net units per 100 questions with $S=57.84\%$, versus 1.19 for RouteLLM and $-1.12$ for Autonomous Diagnosis. Compared with RouteLLM, CaRI raises raw gain from 5.33 to 8.54 and still leads when forced abstention is disabled at matched budgets, earning 4.37 versus 2.28 raw~units.

Our contributions are threefold:\nopagebreak
\begin{itemize}[leftmargin=*,itemsep=1.5pt,topsep=2pt]
\item \textbf{Intervention-utility evaluation.} We score UQ by downstream utility and establish when higher error AUROC lowers utility: kernel language entropy ranks second in error AUROC yet fourth under CaRI, while token entropy trails P(TRUE) under full revision yet ranks first under~CaRI.
\item \textbf{Risk-attributed four-action control.} CaRI pairs calibrated input and answer risk profiles to screen drafts, guide one edit, and route among keeping, revising, escalating, and abstaining without strong-model preference~labels.
\item \textbf{Empirical attribution.} We decompose gains across all four actions, isolate what risk categories add beyond scalar error probabilities, and verify gains at matched budgets without forced~abstention.
\end{itemize}

\section{Evaluating intervention utility}
\label{sec:framework}

\subsection{Separating selection from intervention}
Given a question $x_i$ and context $c_i$, a generator produces a draft $y_i^{(0)}$. A selection rule flags a subset for review while leaving unflagged drafts unchanged. Because flagging easier questions can inflate gains, we decouple the two stages: we fix the intervention when comparing UQ estimators and fix the question set when comparing interventions. Initial and final quality $z_i^{(0)}, z_i^{(1)}$ are graded as correct $\mathcal{C}$, incorrect $\mathcal{I}$, abstention $\mathcal{A}$, or valid partial $\mathcal{P}$.

\subsection{Error detection and utility}
We set $U_\lambda(\mathcal{C})=0.5$, $U_\lambda(\mathcal{I})=-0.5$, $U_\lambda(\mathcal{P})=0$, and $U_\lambda(\mathcal{A})=-\lambda$. At the default $\lambda=0$, $\mathcal{A}$ and $\mathcal{P}$ merge into a neutral state $\mathcal{N}$. Per-question gain $\Delta U_i = U_\lambda(z_i^{(1)}) - U_\lambda(z_i^{(0)})$ awards $+1$ for a repair and $-1$ for corrupting a correct draft. Total raw gain $G = \sum_i \Delta U_i$ is reported per 100 questions as $\mathrm{Raw}=100G/N$.

An intervention trajectory $a_i$ invokes auxiliary operations $k\in a_i$ (verification, local revision, extra sampling, retrieval, or escalation), each with resource cost $\rho_k\ge 0$ in a shared physical unit (API price, FLOPs, or latency). Given deployment value $V>0$ for one repaired error ($\Delta U=1$) in that unit, costs convert via $c_k=\rho_k/V$ and add:
\begin{equation}
\begin{aligned}
  c(a_i)&=\frac{1}{V}\sum_{k\in a_i}\rho_k=\sum_{k\in a_i}c_k,\\
  \mathrm{Net}&=\frac{100}{N}\sum_{i=1}^N\bigl(\Delta U_i - c(a_i)\bigr),
\end{aligned}
  \label{eq:net_cost}
\end{equation}
with $c(\mathrm{keep})=0$; anchoring $c_{\rm esc}=c$ fixes any other cost by its physical ratio $c_k=(\rho_k/\rho_{\rm esc})\,c$.

At $\lambda=0$, let $N_s$, $\Delta_s$, and $\bar{c}_s$ be the count, mean raw gain, and mean cost for initial state $s$, with $\Delta_s^{\rm net}=\Delta_s-\bar{c}_s$ and $r_{\mathcal{N}}=N_{\mathcal{N}}/N$. To prevent base-rate skew from masking corruptions or excess cost, cost-adjusted balanced gain is
\begin{equation}
  S = 0.5 + (1 - r_{\mathcal{N}})\frac{\Delta_{\mathcal{C}}^{\rm net} + \Delta_{\mathcal{I}}^{\rm net}}{2} + r_{\mathcal{N}}\Delta_{\mathcal{N}}^{\rm net},
  \label{eq:balanced_s}
\end{equation}
or $S = S_0 - \bar{c}_{\rm bal}$, where $S_0$ is the zero-cost ($c\equiv 0$) score and $\bar{c}_{\rm bal}=(1-r_{\mathcal{N}})\frac{\bar{c}_{\mathcal{C}}+\bar{c}_{\mathcal{I}}}{2}+r_{\mathcal{N}}\bar{c}_{\mathcal{N}}$. For fixed $r_{\mathcal{N}}$, $S$ weights initially correct and incorrect drafts equally, scores $0.5$ for no-op ($<0.5$ means net loss), and satisfies $S_0\in[0,1]$; for decisive answers with transitions $p_{ab}$,
\begin{equation}
  S_0=\tfrac{1}{2}(p_{\mathcal{C}\mathcal{C}}+p_{\mathcal{I}\mathcal{C}}).
  \label{eq:s_binary}
\end{equation}
Section~\ref{sec:setup} sets our default cost schedule; sensitivity across four cost ratios appears in Figure~\ref{fig:cost_regimes}.

\begin{proposition}[Non-Equivalence of Error Detection and Intervention Utility]
\label{prop:decoupling}
At $\lambda=0$, consider two equal strata with decisive drafts, error rates $p_k$, and a fixed intervention. In stratum $k$, let $r_k$ be the repair rate given an incorrect draft, $c_k$ the corruption rate given a correct draft, and $a_k^s$ the transition rate to neutral given state $s$. Expected gain per intervened draft is
\begin{equation}
\begin{aligned}
  \Delta U_k &= p_k\bigl(r_k + \tfrac{1}{2}a_k^{\mathcal{I}}\bigr) \\
             &\quad - (1-p_k)\bigl(c_k + \tfrac{1}{2}a_k^{\mathcal{C}}\bigr).
\end{aligned}
\label{eq:stratum_gain}
\end{equation}
At a 50\% budget, if $p_1>p_2$ while $\Delta U_1<0<\Delta U_2$, prioritizing stratum 1 yields higher error AUROC yet strictly lower utility than the reverse order when within-stratum rankings are~unchanged.
\end{proposition}
\noindent Proofs are in Appendix~\ref{app:proofs}. An estimator that focuses on hard-to-fix errors can thus beat others on AUROC while losing on utility, as we observe for revision and escalation next in Section~\ref{sec:useful}.

\section{Why scalar error risk is not enough}
\label{sec:useful}

Before detailing CaRI in Section~\ref{sec:method}, we diagnose three empirical failure modes of scalar error risk using the calibrated risk estimator and six-benchmark protocol introduced in Sections~\ref{sec:method} and~\ref{sec:setup}.

\begin{figure}[!t]
  \centering
  \includegraphics[width=.90\columnwidth]{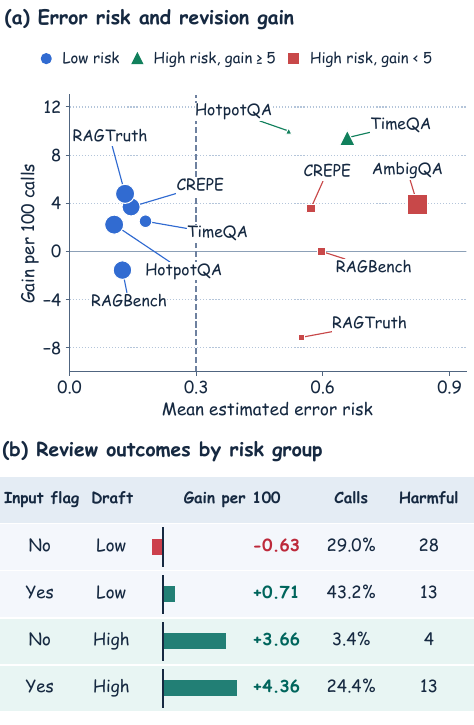}
\caption{Raw gain per 100 revision calls when every edit is accepted. Panel (a) shows Qwen3.5-9B risk strata sized by sample count; panel (b) shows call shares and harmful edits across four generators. Stratum definitions appear in Appendix~\ref{app:riskgroups}.}
  \label{fig:prop12}
\end{figure}

\paragraph{Error risk and return.}
High error risk does not imply high revision return. In Figure~\ref{fig:prop12}a, the highest-risk AmbigQA stratum yields 3.90 units per 100 calls, whereas high-risk HotpotQA and TimeQA yield more than twice as much, and lower-risk RAGTruth drafts outperform higher-risk ones. Input warnings can likewise fire even when a draft avoids the pitfall: flagged inputs paired with low-risk drafts consume 43\% of revision calls in Figure~\ref{fig:prop12}b yet deliver only 0.71 units per 100 calls, less than a fifth of the 4.27 for high-risk~drafts.

\begin{figure}[!t]
\centering
\includegraphics[width=\columnwidth]{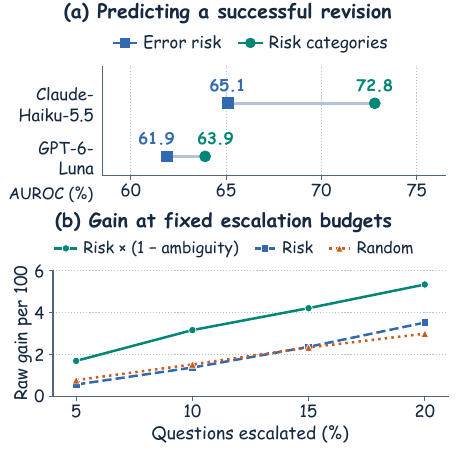}
\caption{(a) Predicting repairable errors on held-out generators under both judges. (b) Escalation raw gain per 100 without local~revision.}
\label{fig:effects}\end{figure}

\paragraph{Repairable errors.}
Risk categories predict repairability before editing. Holding out each generator on incorrect drafts in Figure~\ref{fig:effects}a, the ten categories raise repair AUROC over scalar risk from 61.9\% to 63.9\% under GPT-6-Luna and from 65.1\% to 72.8\% under Claude-Haiku-5.5. Among high-risk GPT-6-Luna errors with $v_0\geq 0.70$, revision fixes only 3.7\% of 435 drafts flagging Query Ambiguity or Insufficient Context at 0.50 or above, versus 23.9\% for the other 71~errors.

\begin{figure*}[t]
  \centering
  \includegraphics[width=\textwidth]{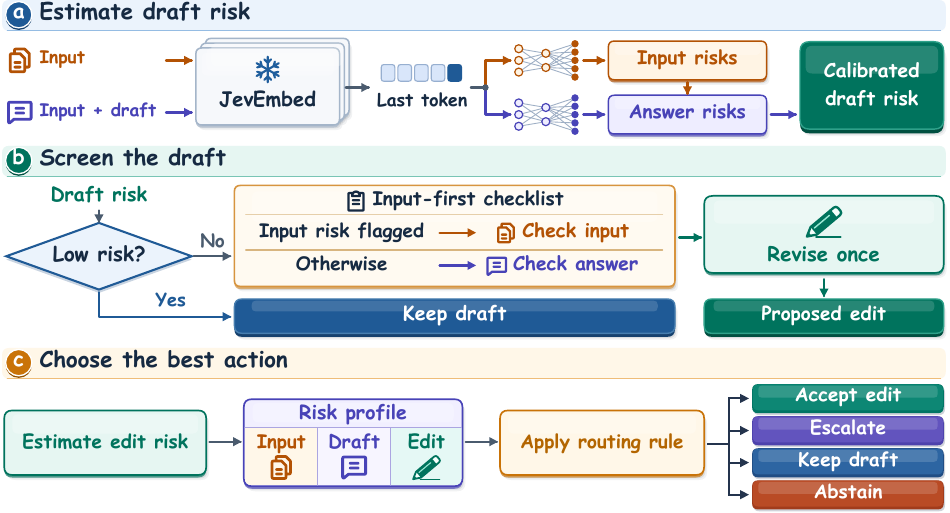}
\caption{Overview of CaRI: it screens low-risk drafts, requests at most one risk-guided edit, and combines calibrated bilateral risk profiles to keep, revise, escalate, or~abstain.}
\label{fig:architecture}
\end{figure*}

\paragraph{Escalation targeting.}
Without local revision, Figure~\ref{fig:effects}b shows ranking escalations to Qwen3.5-27B by draft risk $v_0$ earns 1.38 raw gain at 10\% budget, below 1.53 from random selection. Discounting ambiguity via $v_0(1-q)$, formalized in Proposition~\ref{prop:escalation}, more than doubles raw gain to 3.17 and leads across all budgets. With local revision, ambiguity discounting adds 1.84 and 1.68 units at 15\% and 20\%; budget details appear in Appendix~\ref{app:escstats}.

\section{CaRI}
\label{sec:method}

\subsection{Input and answer risks}
\label{sec:mismatch}
We separate five input risks, such as query ambiguity and distracting evidence, from five answer defects, such as factual errors and unsupported claims, defined in Appendix~\ref{app:annotation}. An input hazard does not guarantee an error: in Figure~\ref{fig:motivation}, the draft picks the right date despite two dates in context, so input-only triggers risk corrupting valid~answers.

\begin{proposition}[Value of screening]
\label{prop:mismatch}
Among drafts with a flagged input risk $\mathcal{H}_{\rm in}$, let a fraction $\rho$ have no answer risk, with subgroup mean gains $g_{\rm mit}$ and $g_{\rm aff}$. Reviewing all flagged inputs yields
\begin{equation}
  \mathbb{E}[\Delta U_{\text{all}} \mid \mathcal{H}_{\text{in}}] = (1-\rho)\,g_{\text{aff}} + \rho\,g_{\text{mit}}.
  \label{eq:mismatch}
\end{equation}
At review cost $d$, skipping drafts without answer risk changes cost-adjusted utility by $\rho(d-g_{\rm mit})$.
\end{proposition}
\noindent Figure~\ref{fig:prop12}b estimates both means empirically using predicted draft risk as a~proxy.

\subsection{Estimating the probability of error}
\label{sec:diagnostic}
In Figure~\ref{fig:architecture}a, a frozen encoder \citep{hitsztmg2026jevembed} computes $\mathbf{h}_{\rm in}=\mathrm{Enc}(x,c)$ and $\mathbf{h}_{\rm ans}=\mathrm{Enc}(x,c,y)$, reused downstream as in Appendix~\ref{app:impl}. An input probe predicts five input risk probabilities $\mathbf{p}_{\rm in}$ from $\mathbf{h}_{\rm in}$, and the answer head combines $\mathbf{h}_{\rm ans}$, $\mathbf{h}_{\rm ans}-\mathbf{h}_{\rm in}$, and $\mathbf{p}_{\rm in}$ via $\mathbf{W}_+=\mathrm{softplus}(\mathbf{W}_{\rm raw})$:
\begin{equation}
\begin{aligned}
  \mathbf{z} &= \mathbf{h}_{\text{ans}} + \beta(\mathbf{h}_{\text{ans}} - \mathbf{h}_{\text{in}}), \\
  \mathbf{p}_{\text{ans}} &= \sigma\!\left(\mathbf{W}_{\text{lin}}\mathbf{z} + \mathbf{b} + \mathbf{W}_+^\top \mathbf{p}_{\text{in}}\right).
\end{aligned}
\label{eq:bilateral_diff}
\end{equation}
We learn $\beta$ with the head, zero-initialize $\mathbf{b}$, and aggregate $\mathbf{p}_{\rm ans}$ through a Noisy-OR layer \citep{pearl1988probabilistic} with weights $\gamma_j\in(0,1)$, leak $\pi_{\text{leak}}\in(0,0.35)$, and Platt calibration $(a,b)$ \citep{platt1999probabilistic}:
\begin{equation}
\begin{aligned}
  v_{\text{raw}}(y) &= 1 - (1-\pi_{\text{leak}})\prod_{j=1}^5 \bigl(1 - \gamma_j p_{\text{ans},j}\bigr), \\
  \mathcal{V}(y \mid x,c) &= \sigma\!\bigl(a\,\operatorname{logit}(v_{\text{raw}}(y)) + b\bigr).
\end{aligned}
\label{eq:noisyor}
\end{equation}

\paragraph{Pairwise ranking loss.}
We train the answer classifier with weighted BCE on the five defect labels and a binary error loss. Because action selection compares a draft against its revision on the same query $x$, we add a within-query ranking loss over incorrect $y^-$ and error-free $y^+$ using $\ell(y)=\operatorname{logit}v_{\rm raw}(y)$ and $\Delta\ell=\ell(y^-)-\ell(y^+)$:
\begin{equation}
  \mathcal{L}_{\rm pair}=\mathbb{E}_{(y^-,y^+)\mid x}\log\bigl(1+\exp(-\Delta\ell)\bigr).
  \label{eq:lpair}
\end{equation}
Classifier ablations appear in Appendix~\ref{app:ablations}.

\subsection{Choosing an action}
\label{sec:closedloop}

Let $v_0$ and $v_1$ be the calibrated error probabilities of the draft and proposed edit after prior adjustment for a given~generator.

\paragraph{Screening.}
CaRI keeps drafts with $v_0<0.15$. Otherwise, it requests one edit via the Input-first prompt, targeting flagged input risks and falling back to answer risks when none fire, as shown in Figure~\ref{fig:architecture}b. Prompt templates appear in Appendix~\ref{app:prompts}, and a Joint prompt is compared in Appendix~\ref{app:routingprompts}.

\paragraph{Local decisions.}
We rescore the edit with the same classifier, as in Figure~\ref{fig:architecture}c, forming a 19-dimensional profile from four scalar summaries and fifteen category probabilities:
\begin{equation}
\begin{aligned}
s&=[v_0,v_1,v_0-v_1,\min(v_0,v_1)],\\
\phi&=[s,\mathbf{p}_{\rm in},\mathbf{p}_{\rm ans}^{(0)},\mathbf{p}_{\rm ans}^{(1)}].
\end{aligned}
    \label{eq:bilat_profile}
\end{equation}
At $\lambda=0$, two ridge heads ($\alpha=15$) fit on local calibration pairs predict revision and abstention gains, $\hat{u}_a=\mathbf{w}_a^\top\phi+b_a$ with $\hat{u}_{\rm keep}=0$, against targets
\begin{equation}
  t_{\rm rev}=U_0(z_1)-U_0(z_0),\qquad t_{\rm abs}=-U_0(z_0).
  \label{eq:eu_heads}
\end{equation}
Without a stronger model, CaRI selects the local action maximizing predicted gain:
\begin{equation}
 \hat{a}=\arg\max_{a\in\{\rm keep,rev,abs\}}\hat{u}_a.
 \label{eq:closedloop_gate}
\end{equation}

\begin{proposition}[Local decision bound]
\label{prop:closedloop}
If each $\hat{u}_a$ differs from its conditional expectation given $\phi$ by at most $\xi$, then Eq.~\eqref{eq:closedloop_gate} incurs regret at most $2\xi$ among the three local actions and achieves expected gain at least $-\xi$.
\end{proposition}
\noindent This bound governs Eq.~\eqref{eq:closedloop_gate} and does not cover screening, early acceptance, or~escalation.

\paragraph{Escalation.}
Using query ambiguity $q$ from $\mathbf{p}_{\rm in}$, we score escalation~by
\begin{equation}
 s_{\rm esc}=\min(v_0,v_1)(1-q).
 \label{eq:esc}
\end{equation}
Here $\min(v_0,v_1)$ stays high only when both draft and edit remain risky, while $1-q$ discounts ambiguous queries without strong-model training~labels.

When a stronger model is available, CaRI applies three ordered rules to each reviewed draft using a shared residual-risk cutoff $\tau_{\rm esc}=0.35$:\nopagebreak
\begin{enumerate}[leftmargin=*,itemsep=1pt,topsep=2pt]
\item Accept the edit if $\hat{u}_{\rm rev}>0$ and $v_1<\tau_{\rm esc}$.
\item Else if $s_{\rm esc}\geq\tau_{\rm esc}$, escalate and return the stronger model's~answer.
\item Else abstain if $\hat{u}_{\rm abs}>\max(0,\hat{u}_{\rm rev})$; otherwise accept the edit if $\hat{u}_{\rm rev}>0$ and keep the draft if~not.
\end{enumerate}
Sharing $\tau_{\rm esc}=0.35$ links both steps to the $0.15$ call cost: escalating below $0.35$ risk rarely pays off, and requiring $v_1<\tau_{\rm esc}$ in step~1 lets still-risky edits proceed to step~2 rather than blocking escalation; see Appendix~\ref{app:escstats} for sensitivity. Without forced abstention, step~3 compares only keeping against revising, though generators may still~decline.

\begin{proposition}[Escalation under a fixed budget]
\label{prop:escalation}
Consider strata $U$ and $S$ with constant draft risks $p_k$, ambiguity scores $q_k$, and mean escalation gains $g_k$. Suppose $p_U>p_S$ yet $g_U<g_S$, and each stratum can fill the budget. Under random tie-breaking, ranking by $p_k$ forfeits $g_S-g_U$ per call relative to $S$, while $p_k(1-q_k)$ reverses the order whenever $p_S(1-q_S)>p_U(1-q_U)$.
\end{proposition}
\noindent Proposition~\ref{prop:escalation} isolates ambiguity discounting before revision; in practice, Eq.~\eqref{eq:esc} combines it with post-revision risk $\min(v_0,v_1)$.

\paragraph{Prior adjustment.}
Because generators differ in baseline error rates, we can adapt $\mathcal{V}$ to a target prior $\pi_M$ when class-conditional score distributions hold \citep{saerens2002adjusting}:
\begin{equation}
  \tilde{\mathcal{V}}_M(y) = \sigma\!\left(\operatorname{logit}\mathcal{V}(y) + \log\frac{\pi_M(1-\pi_0)}{\pi_0(1-\pi_M)}\right).
  \label{eq:priorshift}
\end{equation}
Both heads are refit on the same 50 calibration questions used for $\pi_M$. Appendix~\ref{app:ablations} compares the source prior $\pi_0$, held-out calibration, and a retrospective full-prior~reference.

\section{Experimental Setup}
\label{sec:setup}

\begin{table*}[!t]\centering\scriptsize\setlength{\tabcolsep}{1.6pt}\renewcommand{\arraystretch}{0.96}
\begin{tabular*}{\linewidth}{@{\extracolsep{\fill}}lrrrrrrrrrrrrrr@{}}
\toprule
& \multicolumn{2}{c}{AmbigQA} & \multicolumn{2}{c}{CREPE} & \multicolumn{2}{c}{HotpotQA} & \multicolumn{2}{c}{TimeQA} & \multicolumn{2}{c}{RAGBench} & \multicolumn{2}{c}{RAGTruth} & \multicolumn{2}{c}{\textbf{Overall}}\\
\cmidrule(lr){2-3}\cmidrule(lr){4-5}\cmidrule(lr){6-7}\cmidrule(lr){8-9}\cmidrule(lr){10-11}\cmidrule(lr){12-13}\cmidrule(l){14-15}
Method & Net & $S$\,(\%) & Net & $S$\,(\%) & Net & $S$\,(\%) & Net & $S$\,(\%) & Net & $S$\,(\%) & Net & $S$\,(\%) & Net & $S$\,(\%)\\
\midrule
\multicolumn{15}{@{}c@{}}{\textbf{Qwen3.5-4B}}\\
UniAbs & \textbf{32.06} & 50.00 & $-$6.02 & \underline{50.00} & $-$34.98 & 50.00 & $-$14.99 & 50.00 & $-$23.62 & 50.00 & $-$1.71 & 50.00 & $-$8.41 & 50.00\\
GenRev & $-$1.14 & 44.84 & $-$7.49 & 44.61 & $-$0.51 & \textbf{62.59} & 5.15 & 60.51 & \textbf{1.88} & \textbf{63.58} & $-$2.28 & 48.28 & $-$0.73 & 51.34\\
AutDiag & 1.96 & \underline{50.47} & $-$3.50 & 47.64 & \textbf{1.16} & 61.51 & \textbf{7.50} & \underline{62.56} & \underline{$-$0.52} & \underline{55.37} & $-$1.18 & 48.92 & \underline{0.89} & \underline{52.23}\\
Indep & $-$2.25 & 29.44 & $-$12.22 & 41.69 & $-$7.23 & \underline{62.20} & $-$2.94 & 55.37 & $-$16.13 & 47.18 & $-$19.20 & 31.63 & $-$10.04 & 43.78\\
RouteLLM & 0.10 & 48.17 & \textbf{$-$0.53} & \textbf{50.16} & $-$1.63 & 51.20 & 1.60 & 54.14 & $-$1.28 & 52.11 & \underline{$-$0.23} & \underline{50.10} & $-$0.33 & 50.54\\
\textbf{CaRI} & \underline{30.10} & \textbf{59.90} & \underline{$-$1.70} & 49.20 & \underline{0.38} & 57.84 & \underline{6.26} & \textbf{63.04} & $-$1.93 & 54.21 & \textbf{0.14} & \textbf{50.25} & \textbf{5.41} & \textbf{58.27}\\
\midrule
\multicolumn{15}{@{}c@{}}{\textbf{Qwen3.5-9B}}\\
UniAbs & \textbf{32.77} & \underline{50.00} & $-$12.98 & \underline{50.00} & $-$39.58 & 50.00 & $-$22.39 & 50.00 & $-$28.37 & 50.00 & $-$9.04 & 50.00 & $-$13.50 & 50.00\\
GenRev & 2.61 & 47.55 & $-$5.22 & 48.37 & $-$1.42 & \textbf{67.40} & \textbf{5.19} & \textbf{62.71} & $-$2.16 & 49.08 & $-$2.47 & \underline{50.12} & $-$0.60 & \underline{52.14}\\
AutDiag & 1.63 & 48.49 & \underline{$-$1.23} & \textbf{51.36} & \underline{$-$0.75} & \underline{61.62} & 1.84 & 56.71 & \underline{$-$0.50} & 52.39 & \textbf{0.17} & \textbf{51.97} & \underline{0.19} & 52.04\\
Indep & $-$0.45 & 37.15 & $-$13.12 & 42.31 & $-$6.75 & 54.81 & $-$7.90 & 52.91 & $-$5.17 & \textbf{57.13} & $-$19.55 & 34.41 & $-$8.87 & 45.55\\
RouteLLM & $-$0.18 & 47.94 & \textbf{$-$1.04} & 49.60 & $-$0.91 & 49.98 & $-$0.23 & 51.36 & $-$0.93 & 50.12 & $-$1.23 & 49.50 & $-$0.76 & 49.81\\
\textbf{CaRI} & \underline{29.10} & \textbf{54.45} & $-$4.22 & 47.19 & \textbf{$-$0.20} & 55.11 & \underline{3.02} & \underline{62.18} & \textbf{$-$0.28} & \underline{55.71} & \underline{$-$1.15} & 49.07 & \textbf{4.24} & \textbf{58.61}\\
\midrule
\multicolumn{15}{@{}c@{}}{\textbf{Ministral-3-8B}}\\
UniAbs & \textbf{24.42} & \underline{50.00} & \textbf{8.33} & 50.00 & $-$29.59 & 50.00 & $-$13.67 & 50.00 & $-$12.00 & 50.00 & \textbf{14.34} & 50.00 & $-$1.48 & 50.00\\
GenRev & $-$8.73 & 33.12 & $-$1.16 & 46.50 & $-$2.84 & \underline{55.43} & 1.47 & 58.66 & 1.14 & 53.78 & $-$5.20 & 40.92 & $-$2.52 & 47.85\\
AutDiag & 4.01 & 47.38 & 1.47 & 49.32 & $-$2.14 & 55.36 & \underline{5.54} & \underline{62.80} & $-$1.18 & 51.23 & $-$5.18 & 39.05 & 0.40 & 50.82\\
Indep & $-$10.84 & 27.47 & $-$12.79 & 33.03 & $-$4.16 & 55.17 & $-$6.20 & 52.25 & $-$2.54 & 52.44 & $-$11.88 & 29.81 & $-$8.06 & 42.49\\
RouteLLM & $-$1.26 & 47.11 & \underline{7.89} & \textbf{55.25} & \underline{$-$1.09} & 55.36 & 3.49 & 56.75 & \textbf{4.23} & \textbf{59.32} & \underline{9.67} & \textbf{53.42} & \underline{3.85} & \underline{54.23}\\
\textbf{CaRI} & \underline{21.12} & \textbf{51.13} & 2.89 & \underline{51.04} & \textbf{1.32} & \textbf{58.28} & \textbf{9.09} & \textbf{68.26} & \underline{1.89} & \underline{56.33} & 7.44 & \underline{52.67} & \textbf{7.22} & \textbf{57.85}\\
\midrule
\multicolumn{15}{@{}c@{}}{\textbf{Llama-3.1-8B}}\\
UniAbs & \textbf{18.91} & \underline{50.00} & \textbf{6.96} & 50.00 & $-$25.32 & 50.00 & $-$9.36 & 50.00 & $-$13.66 & 50.00 & $-$4.03 & 50.00 & $-$4.53 & 50.00\\
GenRev & $-$7.09 & 36.55 & $-$4.50 & 43.51 & $-$1.16 & 56.40 & $-$2.50 & 52.62 & $-$4.82 & 47.55 & \underline{$-$0.19} & \underline{50.94} & $-$3.36 & 47.91\\
AutDiag & $-$7.43 & 36.20 & $-$1.81 & 45.37 & $-$4.19 & \underline{56.97} & $-$7.59 & 48.32 & $-$9.86 & 43.71 & $-$4.84 & 46.29 & $-$5.94 & 45.71\\
Indep & $-$6.40 & 31.03 & $-$6.86 & 39.34 & $-$4.26 & \textbf{58.97} & $-$9.89 & 46.46 & $-$5.24 & 50.26 & $-$11.27 & 40.91 & $-$7.33 & 44.83\\
RouteLLM & $-$1.42 & 47.72 & \underline{5.08} & \textbf{52.65} & \underline{0.32} & 56.52 & \underline{5.92} & \underline{59.16} & \textbf{2.22} & \textbf{56.26} & $-$0.22 & 50.70 & \underline{2.00} & \underline{52.99}\\
\textbf{CaRI} & \underline{16.86} & \textbf{50.68} & 3.06 & \underline{51.52} & \textbf{1.72} & 55.41 & \textbf{7.19} & \textbf{61.38} & \underline{0.61} & \underline{53.26} & \textbf{1.33} & \textbf{51.84} & \textbf{5.07} & \textbf{56.64}\\
\bottomrule\end{tabular*}
\caption{Main results across four generators and six benchmarks: per-dataset and pooled Overall net gain per 100 questions and $S$; escalation rates appear in Table~\ref{tab:app_grid24}.}
\label{tab:main}\end{table*}

\paragraph{Models and datasets.}
We evaluate seven generators \citep{qwen2026qwen35,mistral2025ministral,grattafiori2024llama3,deepseek2026v41flash}: four primary models, Qwen3.5-4B, Qwen3.5-9B, Ministral-3-8B, and Llama-3.1-8B, escalation target Qwen3.5-27B, plus Qwen3.5-Plus and DeepSeek-V4.1-Flash under Claude-Haiku-5.5. Queries come evenly from AmbigQA \citep{min2020ambigqa}, CREPE \citep{yu2023crepe}, HotpotQA \citep{yang2018hotpotqa}, TimeQA \citep{chen2021timeqa}, RAGBench \citep{friel2024ragbench}, and RAGTruth \citep{niu2024ragtruth}, strictly disjoint from development queries in Table~\ref{tab:app_splits}.

\paragraph{Evaluation.}
Drafts from the four primary models are evaluated across keeping, local revision, escalating to Qwen3.5-27B, and abstaining. Under a blind four-state protocol, GPT-6-Luna grades the five open-weight models and Claude-Haiku-5.5 grades the four-model local set in Appendix~\ref{app:extra_results}; neither judge shares a family with any generator, with agreement in Table~\ref{tab:judges}. Over 200 paired splits in Appendix~\ref{app:counts}, we estimate $\pi_M$ and fit both heads on 50 local draft--edit pairs per generator and prompt without strong-model labels, evaluating on the other 845~questions.

\paragraph{Baselines.}
We compare four local baselines and one router; prompt templates appear in Appendix~\ref{app:prompts}. \textbf{Uniform Abstention} declines every evaluated question, or every UQ-flagged question under Claude-Haiku-5.5. \textbf{Generic Self-Review} edits without risk cues, \textbf{Autonomous Diagnosis} diagnoses flaws before revising, and \textbf{Independent Reanswer} regenerates at $T=1$ without seeing the draft. Our \textbf{RouteLLM} \citep{ong2025routellm} adaptation routes from pairwise preferences on similar queries using the same frozen encoder, tuned at 0.15 escalation cost and tested at matched~budgets.

\paragraph{Metrics.}
We average raw gain per 100 questions (Raw), cost-adjusted gain (Net), and balanced gain $S$ (\%) from Eqs.~\eqref{eq:net_cost}--\eqref{eq:balanced_s} over generators. By default, we charge $c_{\rm ver}=0.0015$ per encoder pass, $c_{\rm rev}=0.015$ per local generation, and $c_{\rm esc}=0.15$ per escalation to Qwen3.5-27B, a $1\!:\!10\!:\!100$ ratio matching tiered API pricing and our 15\,ms pass in Appendix~\ref{app:impl}. Coverage tracks non-refusals, selective accuracy grades complete answers, and 95\% CIs use 2,000 clustered~bootstraps.

\section{Results}\label{sec:results}
\subsection{Overall performance across benchmarks}\label{sec:perf}

\paragraph{Main results and generator consistency.}
In Table~\ref{tab:main}, CaRI beats every baseline on every generator on both Overall net gain and $S$, reaching 5.48 net gain and $S=57.84\%$ at a 12.6\% escalation rate. Pure routing pays for frequent strong-model calls: RouteLLM escalates over twice as often, cutting its 5.33 raw gain to 1.19 net gain and $S$ to 51.90\%, and turns negative on Qwen3.5-4B and Qwen3.5-9B, while all local-only baselines turn negative once generation cost is charged. This reflects a precision--coverage trade-off: RouteLLM answers 97.76\% of questions versus 82.97\% for CaRI with higher accuracy, 51.14\% versus 47.52\%, whereas CaRI leads on complete answers at 74.23\% selective accuracy versus 65.74\%, avoiding low-confidence guesses. Escalations stay within 10.6--15.6\% across generators in Table~\ref{tab:app_grid24} of Appendix~\ref{app:counts}; without escalation in Table~\ref{tab:matched}, Qwen3.5-27B rises from $-0.01$ to 1.37 skipping 65.1\% of calls, and Claude-Haiku-5.5 results appear in Appendix~\ref{app:archived}.

\paragraph{Benchmark variation and balanced gain.}
Across benchmarks, CaRI is the only method positive on all six datasets because it matches each action to the dominant failure mode: on AmbigQA it escalates 0.23\% and abstains, whereas on TimeQA it escalates 36.44\% to Qwen3.5-27B for top net gain. Baselines succeed only narrowly: Uniform Abstention wins AmbigQA on net gain via its high error rate yet scores $S=50\%$ everywhere, while RouteLLM leads on CREPE and RAGBench. On skewed high-accuracy datasets like HotpotQA, where Qwen3.5 leaves under 20 errors per split, dividing $\Delta_{\mathcal{I}}$ by a tiny error count inflates per-dataset $S$ for noisy baselines like Indep despite negative net gain. Because $S$ normalizes $\Delta_{\mathcal{C}}$ and $\Delta_{\mathcal{I}}$ within each pool, Overall $S$ across 845 questions is not the linear mean of the six dataset scores, a Simpson's-paradox shift across opposite base~rates.

\begin{table}[!t]\centering\scriptsize
\setlength{\tabcolsep}{2.5pt}\renewcommand{\arraystretch}{1.02}
\begin{tabular*}{\linewidth}{@{\extracolsep{\fill}}lrrrr@{}}
\toprule
Method & Raw $\uparrow$ & Net $\uparrow$ & $S$\,(\%) $\uparrow$ & Acc.~(\%)\\
\midrule
Random & 1.99 & 0.10 & 50.51 & 47.04\\
Error risk & 1.95 & $-$0.25 & 49.99 & 46.77\\
RouteLLM & \underline{2.28} & \underline{0.24} & \underline{50.65} & \underline{47.28}\\
\midrule
\textbf{CaRI} & \textbf{4.37} & \textbf{1.31} & \textbf{52.33} & \textbf{49.45}\\
\bottomrule\end{tabular*}
\caption{Matched 12.6\% escalation without forced abstention under the GPT-6-Luna judge.}
\label{tab:matched_routers}\end{table}

\begin{table}[!t]\centering\scriptsize
\setlength{\tabcolsep}{2pt}\renewcommand{\arraystretch}{1.02}
\begin{tabular*}{\linewidth}{@{\extracolsep{\fill}}lrrrr@{}}
\toprule
Variant & Net $\uparrow$ & $S$\,(\%) $\uparrow$ & Rev.\ (\%) $\downarrow$ & Harm $\downarrow$\\
\midrule
\textbf{Full CaRI} & \textbf{5.48} & \textbf{57.84} & \textbf{52.15} & \textbf{7.07}\\
w/o Screening & 4.72 & 57.50 & 100.00 & 10.27\\
w/o Early-accept & 2.29 & 53.61 & 52.15 & 7.11\\
w/o Category features & 4.12 & 55.93 & 52.15 & 7.27\\
w/o Ambiguity discount & 0.76 & 52.03 & 52.15 & 8.89\\
w/o Both (Error risk) & 0.62 & 51.83 & 52.15 & 9.07\\
w/o Forced abstention & 1.31 & 52.33 & 52.15 & 7.48\\
\bottomrule\end{tabular*}
\caption{Component ablation under GPT-6-Luna.}
\label{tab:ablation}\end{table}

\subsection{Matched budgets and ablations}\label{sec:sources}

\paragraph{Routing quality.}
Table~\ref{tab:matched_routers} compares routers without forced abstention at matched escalation budgets of 12.6\% overall. Ranking by error risk yields 1.95 raw gain, just below random selection at 1.99. CaRI reaches 4.37 raw and 1.31 net gain versus 2.28 and 0.24 for RouteLLM, while also improving $S$ and accuracy. Penalty sweeps appear in Appendix~\ref{app:ablations}.

\paragraph{Controller components.}
In Table~\ref{tab:ablation}, every ablation lowers net gain and $S$. Net gain falls by 1.36 without categories, 4.72 without ambiguity discounting, 4.85 without both, and 3.19 without early acceptance. Without screening, the revision rate rises from 52.15\% to 100\%, harm increases by 45\%, and net gain falls by~0.76.

\subsection{Action attribution and cost sensitivity}\label{sec:ablations}

\begin{figure}[!t]
\centering
\includegraphics[width=.98\columnwidth]{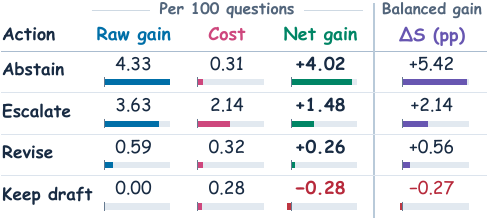}
\vspace{-4pt}
\caption{CaRI gain and cost by action under GPT-6-Luna. Total $\Delta S$ is $+7.84$ percentage points.}
\label{fig:shares}
\end{figure}

\begin{figure}[!t]
\centering
\includegraphics[width=\columnwidth]{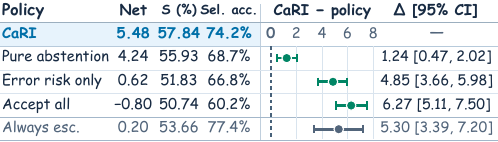}
\caption{Paired net gain advantage of CaRI. Always escalating is a reference policy.}
\label{fig:fixed}
\end{figure}

\paragraph{Gains by action.}
Figure~\ref{fig:shares} attributes 49\% of raw gain, 32\% of net gain, and 34\% of $\Delta S$ to revisions and escalations. Relying on abstention alone reduces coverage and costs 1.24 net units relative to CaRI. All four paired intervals in Figure~\ref{fig:fixed} favor CaRI. Accepting all edits loses utility. Always escalating nets just 0.20 after 15.00 in call costs. CaRI leads on net gain and $S$ at a total cost of 3.06.

\begin{figure}[!t]
\centering
\includegraphics[width=.99\columnwidth]{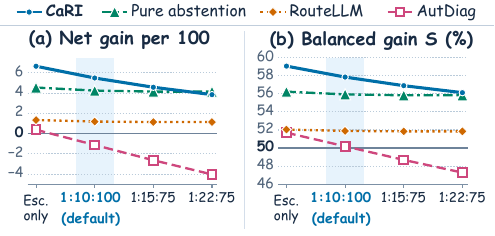}
\vspace{-4pt}
\caption{Cost sensitivity under GPT-6-Luna. Ratios follow $c_{\rm ver}\!:\!c_{\rm rev}\!:\!c_{\rm esc}$ (Appendix~\ref{app:escstats}).}
\label{fig:cost_regimes}
\end{figure}

\begin{figure*}[!t]
  \centering
  \includegraphics[trim=2 1 10 1,clip,width=\textwidth]{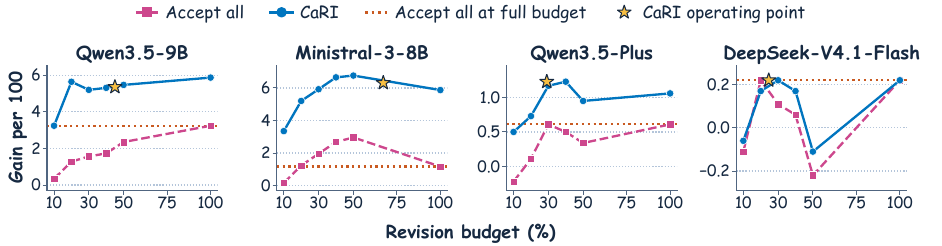}
  \vspace{-4pt}
\caption{Raw gain per 100 questions under the Claude-Haiku-5.5 judge without escalation. Stars mark automatic screening. Vertical scales vary by~generator.}
  \label{fig:budget_curves}
\end{figure*}

\paragraph{Cost sensitivity.}
CaRI leads on $S$ in all four regimes and on net gain in three (Figure~\ref{fig:cost_regimes}). At $1\!:\!22\!:\!75$, pure abstention beats CaRI by 0.30 net units. AutDiag loses utility once local calls are priced. CaRI beats RouteLLM by 2.70--5.30 net units and breaks even with always escalating near $c_{\rm esc}=0.084$. CaRI retains 5.21--5.72 net units for $\tau_{\rm esc}\in[0.25,0.45]$. Prompt ablations appear in Appendix~\ref{app:routingprompts}.

\paragraph{Local revision, classifier, and cases.}
Supporting checks confirm robustness beyond escalation. Without escalation in Table~\ref{tab:matched}, CaRI lifts all five models from 0.79 to 4.59 on Input-first and 0.77 to 4.61 on Joint while cutting harm over 75\% and skipping 51.3\% of calls. On held-out folds, Noisy-OR beats MLPs on macro AUROC, 75.81\% vs.\ 70.54\%, and unsupported-claim F1, 0.1905 vs.\ 0.0324 frozen and 0.1560 best, while dropping ranking loss cuts gain from 4.83 to 4.47 and raises harm to 31; full tables are in \mbox{Appendices~\ref{app:extra_results}--\ref{app:prompts}}, and Appendix~\ref{app:cases} gives qualitative~cases.

\subsection{Interaction with uncertainty estimators}\label{sec:uq_budget}

\begin{figure}[!t]
\centering
\includegraphics[width=.98\columnwidth]{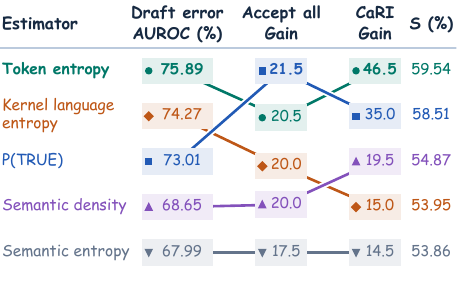}
\vspace{-2pt}
\caption{Estimator ranks on Qwen3.5-9B by error AUROC and total raw gain without escalation. $S$ gives balanced gain under~CaRI.}
\label{fig:uq_rank}
\end{figure}

Figure~\ref{fig:uq_rank} confirms Proposition~\ref{prop:decoupling}: downstream policies flip UQ rankings. Kernel language entropy ranks second in AUROC on Qwen3.5-9B yet fourth under CaRI because its top-uncertainty drafts often reflect unrepairable ambiguity, while token entropy trails P(TRUE) under full revision (20.5 vs.\ 21.5) yet leads under CaRI at 46.5 units and $S=59.54\%$ with 246 vs.\ 294 edits. In Table~\ref{tab:app_w2_equal_budget} of Appendix~\ref{app:budget}, a token-entropy shortlist ranked by risk leads at 15\% and 25\%, while unrestricted risk leads at 33\%, so UQ prefiltering helps at tight budgets but drops repairable drafts later. In Figure~\ref{fig:budget_curves}, Claude-Haiku-5.5 gains saturate past 20--40\%, reviewing 67.2\% on Ministral vs.\ 24.6\% on~DeepSeek.

\section{Related Work}
\label{sec:related}

\paragraph{Evaluating uncertainty.}
UQ methods gauge reliability via token or semantic entropy \citep{malinin2021uncertainty,kuhn2023semantic,farquhar2024semantic}, similarity \citep{nikitin2024kle,qiu2024semanticdensity}, and self-assessment \citep{kadavath2022mostly,manakul2023selfcheckgpt,tian2023justask,xiong2024express}, scored by error AUROC and risk--coverage \citep{geifman2017selective,kamath2020selective,whitehead2022reliable}. Closest to us, \citet{zhang2026calibration} estimate oversight value and \citet{zhang2026when} study revision trust; we isolate how UQ interacts with revision and~routing.

\paragraph{Revision and abstention.}
Uncertain systems can abstain \citep{cole2023selectively,feng2024abstain} or self-correct \citep{madaan2023selfrefine,dhuliawala2024cove,shinn2023reflexion}, though unguided edits can harm valid drafts \citep{huang2024cannot,tyen2024cannotfind}. Critics verify claims \citep{paul2024refiner,gou2024critic,min2023factscore}, while input analyses flag ambiguity, false premises, or missing context \citep{min2020ambigqa,kim2023qa2,kasai2023realtimeqa,niu2024ragtruth}. CaRI pairs calibrated probabilities \citep{platt1999probabilistic} of both to guide actions.

\paragraph{Model routing.}
Routers predict difficulty or preference \citep{ding2024hybrid,ong2025routellm}, and cascades check drafts \citep{chen2023frugalgpt}; CaRI tracks persistent risk and discounts~ambiguity.

\section{Conclusion}\label{sec:conclusion}
Scalar error probabilities flag unreliable answers without showing whether another attempt will help. Pairing calibrated input and answer risk profiles, CaRI coordinates keeping, revising, escalating, and abstaining under a unified intervention-cost framework. Across six benchmarks, revisions and escalations supply 49\% of raw gain and 32\% of net gain, and CaRI beats RouteLLM at matched budgets without forced abstention. Because downstream policies reshape which errors are worth acting on, evaluating UQ requires measuring not just error detection, but which errors an intervention resolves and at what total~cost.

\clearpage
\section*{Limitations}

\paragraph{Scope of the evidence.}
Our escalation experiments use Qwen3.5-27B as the stronger target, and relative routing gains can vary with the target model and its price. Neither GPT-6-Luna nor Claude-Haiku-5.5 shares a family with any generator, but agreement between automatic judges does not establish agreement with humans. Held-out generators also share evaluation questions.

\paragraph{Cost.}
Our default verification, revision, and escalation cost ratio is $1\!:\!10\!:\!100$. Figure~\ref{fig:cost_regimes} compares it with charging only for escalation and with ratios of $1\!:\!15\!:\!75$ and $1\!:\!22\!:\!75$. In deployment, actual cost ratios still vary with hardware, API pricing, UQ sampling overhead, and output token length, and a fixed escalation threshold need not remain optimal across arbitrary price~regimes.

\section*{Ethics Statement}
We used AI tools to help identify and review relevant literature, write code for our experiments, and edit and format the manuscript. All six benchmarks (\texttt{AmbigQA}, \texttt{CREPE}, \texttt{HotpotQA}, \texttt{TimeQA}, \texttt{RAGBench}, \texttt{RAGTruth}) are publicly available research datasets used under their respective licenses, with no personal data collected. High-stakes applications require human oversight even when the system can abstain or reduce harmful~edits.

\bibliography{references}


\appendix

\section{Formal Proofs}
\label{app:proofs}

\subsection{Proof of Proposition~\ref{prop:decoupling}}
\begin{proof}

For two equal strata with initial error rates $p_k$, conditioning on initial correctness gives
\begin{align*}
\mathbb{E}[\Delta U \mid \mathcal{R}_k]
&= p_k\bigl(r_k + \tfrac{1}{2}a_k^{\mathcal{I}}\bigr) \\
&\quad - (1-p_k)\bigl(c_k + \tfrac{1}{2}a_k^{\mathcal{C}}\bigr) = \Delta U_k.
\end{align*}
With rankings fixed within strata, only pairs from different strata change order. Ranking $\mathcal{R}_1$ first instead of $\mathcal{R}_2$ changes AUROC by
\begin{align*}
\Delta\mathrm{AUROC}
&= \frac{p_1(1-p_2) - p_2(1-p_1)}{(p_1+p_2)(2-p_1-p_2)} \\
&= \frac{p_1 - p_2}{(p_1+p_2)(2-p_1-p_2)} > 0
\end{align*}
for $p_1>p_2$. At a 50\% budget the respective population gains are $\Delta U_1/2<0<\Delta U_2/2$. With no neutral outcomes and ties within strata, $(p,r,c)$ of $(.6,.05,.20)$ and $(.4,.60,.05)$ give AUROCs of 60\% and 40\% and population gains of $-.025$ and $+.105$.

At zero cost ($c\equiv 0$), $\Delta_{\mathcal C}\in[-1,0]$ and $\Delta_{\mathcal I}\in[0,1]$, so their mean and $\Delta_{\mathcal N}$ lie in $[-0.5,0.5]$ and $S_0\in[0,1]$. Adding general intervention costs $c(a_i)\ge 0$ shifts each $\Delta_s$ by $-\bar c_s$, yielding $S=S_0-\bar c_{\rm bal}$; no-op ($c(\mathrm{keep})=0$) always scores $0.5$ regardless of prevalence. With only decisive states and zero cost, $\Delta_{\mathcal C}=p_{\mathcal C\mathcal C}-1$ and $\Delta_{\mathcal I}=p_{\mathcal I\mathcal C}$, giving Equation~\eqref{eq:s_binary}.

\end{proof}

\subsection{Proof of Proposition~\ref{prop:mismatch}}
\begin{proof}
Partition $\mathcal H_{\rm in}$ by answer risk. Total expectation gives Eq.~\eqref{eq:mismatch}. Skipping the mitigated group removes $\rho(g_{\rm mit}-d)$ from expected cost-adjusted gain, proving the~claim.
\end{proof}

\subsection{Proof of Proposition~\ref{prop:closedloop}}
\begin{proof}

Let $u(a)$ be conditional mean gain given $\phi$ and $a^*$ maximize it. A uniform error bound gives
\[
u(a^*)\le\hat u(a^*)+\xi\le\hat u(\hat a)+\xi\le u(\hat a)+2\xi.
\]
Keeping earns zero, so $\hat u(\hat a)\ge0$ and $u(\hat a)\ge-\xi$.

Under class-conditional score invariance, the likelihood ratio is unchanged. Posterior odds therefore scale by the ratio of target to source prior odds, giving Eq.~\eqref{eq:priorshift}.

\end{proof}

\subsection{Proof of Proposition~\ref{prop:escalation}}
\begin{proof}
Both groups can fill the budget. Ranking by $p_k$ selects only $U$. Random tie breaking gives mean gain $g_U$ per call. Prioritizing $S$ gives $g_S$ at the same cost. The difference is $g_S-g_U$. The stated inequality on the adjusted scores places all of $S$ first. Without constant scores within groups, an ordering of group means alone would not imply this~result.
\end{proof}
\raggedbottom
\setcounter{dbltopnumber}{2}
\renewcommand{\dbltopfraction}{0.83}

\section{Additional decision analyses}\label{app:route}
\subsection{Evaluation samples and splits}\label{app:counts}
Each dataset contributes 150 questions. Five AmbigQA questions lack input scores, leaving 895 per primary generator. Each of 200 splits uses the same 50 calibration and 845 test questions across models. With $e_0$ calibration errors, the estimated prior is $(e_0+0.5)/51$. For paired intervals, we average test differences by question across splits and generators before resampling questions.
\paragraph{Routing baseline.}
Our RouteLLM adaptation weights model preferences on each calibration split by question similarity. We evaluate it on the same question splits as the fixed policies in Figure~\ref{fig:fixed}. Table~\ref{tab:app_grid24} reports escalation rates across all four primary generators and six benchmarks.

\begin{table*}[!t]\centering\footnotesize
\setlength{\tabcolsep}{3pt}\renewcommand{\arraystretch}{1.06}
\begin{tabular*}{\linewidth}{@{\extracolsep{\fill}}lrrrrrrr|rrrrrrr@{}}
\toprule
& \multicolumn{7}{c|}{RouteLLM escalated (\%)} & \multicolumn{7}{c}{\textbf{CaRI} escalated (\%)}\\
\cmidrule(lr){2-8}\cmidrule(l){9-15}
Generator & Amb. & CRP. & Hotp. & Time & RGB. & RGT. & Mean & Amb. & CRP. & Hotp. & Time & RGB. & RGT. & Mean\\
\midrule
Qwen3.5-4B & 18.6 & 18.6 & 13.4 & 20.7 & 19.1 & 24.1 & 19.1 & 0.2 & 7.0 & 5.9 & 33.8 & 12.1 & 4.4 & 10.6\\
Qwen3.5-9B & 13.6 & 8.8 & 4.9 & 10.6 & 7.3 & 12.7 & 9.6 & 0.0 & 11.1 & 3.5 & 38.3 & 11.2 & 5.4 & 11.6\\
Ministral-3-8B & 19.7 & 58.4 & 28.1 & 28.3 & 54.1 & 59.8 & 41.5 & 0.6 & 10.7 & 6.4 & 38.6 & 18.4 & 18.7 & 15.6\\
Llama-3.1-8B & 10.4 & 51.6 & 32.7 & 38.2 & 46.2 & 36.6 & 36.1 & 0.1 & 17.7 & 5.7 & 35.0 & 12.7 & 4.5 & 12.7\\
\midrule
\textbf{Mean} & 15.6 & 34.3 & 19.8 & 24.5 & 31.7 & 33.3 & 26.6 & 0.2 & 11.6 & 5.4 & 36.4 & 13.6 & 8.3 & 12.6\\
\bottomrule\end{tabular*}
\caption{Escalation rates (\%) by primary generator and dataset under the GPT-6-Luna judge. All four local baselines never escalate (0\%).}
\label{tab:app_grid24}\end{table*}

\subsection{Escalation budgets}\label{app:escstats}
We compare $v_0(1-q)$ with $v_0$ on the same questions in Figure~\ref{fig:effects}b. Across escalation budgets of 5\%, 10\%, 15\% and 20\%, discounting ambiguity consistently outperforms draft risk alone on raw gain per 100 questions.

At 10\%, accuracy rises from 46.12\% to 48.44\% even as mean harmful changes rise slightly from 1.8 to 2.0 per generator. These rankings use only the draft and input.

\paragraph{Allowing local revision.}
With local revision enabled and forced abstention disabled, ambiguity weighting yields 2.64, 4.13, 5.15 and 6.13 raw units per 100 questions at budgets of 5\%, 10\%, 15\% and 20\%. The corresponding advantages are 0.81, 1.58, 1.84 and 1.68 units. These settings fix the fraction of calls rather than matching each split in Table~\ref{tab:matched_routers}.

\paragraph{Sensitivity to the residual-risk cutoff.}
Across the 200 paired splits, sweeping the shared threshold $\tau_{\rm esc}\in\{0.25,0.30,0.35,0.40,0.45\}$ yields stable net gains of 5.72, 5.61, 5.48, 5.35 and 5.21 per 100 questions ($S$ in 57.49\%--58.18\%) while escalations decrease smoothly from 18.0\% to 9.3\%, showing that $\tau_{\rm esc}=0.35$ is not cherry-picked and outperforms all baselines across the range. Fixing $\tau_{\rm esc}=0.35$ and varying step~1's acceptance cutoff $\tau_{\rm acc}$ yields nearly identical net gain for any $\tau_{\rm acc}\le 0.35$ (5.47 at 0.20, 5.49 at 0.30, 5.48 at 0.35), whereas removing the guard ($\tau_{\rm acc}=1.0$) lets risky edits block escalation and lowers net gain to~2.29.

\paragraph{Sensitivity to intervention cost ratios.}
Figure~\ref{fig:cost_regimes} reports costs in the order $(c_{\rm ver},c_{\rm rev},c_{\rm esc})$. From left to right, we charge only for escalation $(0,0,0.15)$, use the default $(0.0015,0.015,0.15)$, then raise local costs to $(0.002,0.030,0.15)$ and $(0.002,0.044,0.15)$. Net gain for Autonomous Diagnosis (AutDiag) falls from 0.38 to $-1.12$ at the default, then to $-2.62$ and $-4.02$. The last two settings differ only in revision cost. Pure abstention skips revision and stays at 4.14 net units. CaRI falls from 4.57 to 3.84 but still leads on $S$, 56.12\% versus 55.83\%.

\subsection{Prompt ablation}\label{app:routingprompts}
\begin{table*}[t]\centering\small
\renewcommand{\arraystretch}{1.1}\setlength{\tabcolsep}{2pt}
\begin{tabular*}{\linewidth}{@{\extracolsep{\fill}}llrrrrrrrr@{}}
\toprule
& & \multicolumn{3}{c}{Raw} & \multicolumn{3}{c}{CaRI outcomes} & \multicolumn{2}{c}{Net}\\
\cmidrule(lr){3-5}\cmidrule(lr){6-8}\cmidrule(l){9-10}
Prompt & Generator &\shortstack{Accept\\all}&\shortstack{Error risk\\only}&CaRI&\shortstack{Accuracy\\(\%)}&\shortstack{Harmful\\edits}&\shortstack{Escalated\\(\%)}&\shortstack{Error risk\\only}&CaRI\\
\midrule
\multirow{4}{*}{Input-first} & Qwen3.5-4B & 2.22 & \underline{5.25} & \textbf{8.10} & 49.6 & 7.0 & 10.6 & 0.60 & \textbf{5.41}\\
 & Qwen3.5-9B & 2.13 & \underline{4.49} & \textbf{7.05} & 56.0 & 5.4 & 11.6 & $-$0.50 & \textbf{4.24}\\
 & Ministral-3-8B & 2.56 & \underline{8.06} & \textbf{11.02} & 44.9 & 13.5 & 15.6 & 2.03 & \textbf{7.22}\\
 & Llama-3.1-8B & $-2.93$ & \underline{5.28} & \textbf{7.98} & 39.7 & 2.4 & 12.7 & 0.37 & \textbf{5.07}\\
\midrule
\multirow{4}{*}{Joint} & Qwen3.5-4B & 3.07 & \underline{5.13} & \textbf{8.00} & 49.8 & 5.9 & 11.3 & 0.49 & \textbf{5.21}\\
 & Qwen3.5-9B & 0.90 & \underline{4.64} & \textbf{7.18} & 55.5 & 3.5 & 12.0 & $-$0.53 & \textbf{4.32}\\
 & Ministral-3-8B & $-0.89$ & \underline{7.51} & \textbf{10.81} & 44.4 & 14.5 & 17.3 & 1.13 & \textbf{6.76}\\
 & Llama-3.1-8B & $-0.47$ & \underline{5.07} & \textbf{7.73} & 39.4 & 2.6 & 10.3 & 0.49 & \textbf{5.17}\\
\bottomrule\end{tabular*}
\caption{Prompt ablation by generator; harmful edits are split~means.}
\label{tab:prompt_esc}\end{table*}

\paragraph{Effect of the checklist.}
In Table~\ref{tab:prompt_esc}, Input-first earns 5.48 net units per 100 questions and Joint earns 5.36. Input-first leads on Qwen3.5-4B and Ministral, while Joint leads on Qwen3.5-9B and Llama. Both outperform scalar risk on all four~generators.
\section{Claude-Haiku-5.5 judge and revision analyses}\label{app:extra_results}
\subsection{Local interventions}\label{app:archived}
Claude-Haiku-5.5 grades Qwen3.5-9B, Ministral-3-8B, DeepSeek-V4.1-Flash and Qwen3.5-Plus. The generator mix and eligible questions differ from the GPT-6-Luna judge set. We report direct judge agreement on the shared subset in Table~\ref{tab:judges}.

\begin{table*}[!t]\centering\small\setlength{\tabcolsep}{2pt}
\renewcommand{\arraystretch}{1.13}
\begin{tabular*}{\linewidth}{@{\extracolsep{\fill}}lrrrrrr@{}}
\toprule
&\multicolumn{5}{c}{Raw}&Harmful\\
\cmidrule(lr){2-6}
Method & Qwen3.5-9B & Ministral-3-8B & DeepSeek-V4.1 & Qwen3.5-Plus & Mean & edits\\
\midrule
Uniform Abstention & $-14.36$ & $-6.93$ & $-37.14$ & $-29.11$ & $-21.88$ & \textbf{0}\\
Generic Self-Review & \underline{2.12} & $-0.11$ & \underline{$-0.50$} & 0.95 & 0.61 & 80\\
Autonomous Diagnosis & 1.01 & \underline{1.23} & \textbf{0.22} & \textbf{1.45} & \underline{0.98} & 49\\
Independent Reanswer & $-5.08$ & $-9.16$ & $-0.67$ & $-2.51$ & $-4.36$ & 209\\
\midrule
\textbf{CaRI} & \textbf{5.25} & \textbf{6.15} & \textbf{0.22} & \underline{1.12} & \textbf{3.19} & \underline{19}\\
\bottomrule\end{tabular*}
\caption{Local interventions under the Claude-Haiku-5.5 judge. The mean weights generators equally. Harmful edits count correct drafts changed to errors across generators.}
\label{tab:archive}\end{table*}
We take the union of the questions flagged by the five uncertainty estimators in Appendix~\ref{app:budget}. The union covers 856 of 900 questions. Unflagged drafts contribute zero gain. CaRI screens the flagged drafts and applies Eq.~\eqref{eq:closedloop_gate} to those reviewed. After matching inputs and responses across policies, we evaluate 3,579 generator--question pairs.

In Table~\ref{tab:archive}, CaRI leads on Qwen3.5-9B and Ministral, ties Autonomous Diagnosis on DeepSeek and trails it on Qwen3.5-Plus. It introduces 19 errors compared with 49 for Autonomous Diagnosis. Screening and preselection together avoid 59.0\% of calls on average, ranging from 33.7\% on Ministral to 75.6\% on DeepSeek.

\paragraph{Which questions are withheld?} In Table~\ref{tab:archive}, Uniform Abstention declines every question selected by an uncertainty estimator, whereas in Table~\ref{tab:main} (which has no upstream UQ prefilter) it declines every evaluated question. Pure abstention in Figure~\ref{fig:fixed} applies a threshold to the draft error score. The two rules can therefore withhold different answers.

\paragraph{Matched questions.} In column order, Table~\ref{tab:archive} covers 895, 895, 894 and 895 questions. The respective initial error rates are 28.6\%, 35.3\%, 5.0\% and 12.3\%.

\paragraph{Calibration without preselection.}
Across these generators, mean error AUROC is 75.57\%. With 50 calibration questions per split, local CaRI earns 2.69 raw units per 100 questions, introduces 14.9 errors across generators per split and avoids 57.1\% of calls. On the full sets, the retrospective prior yields 3.28 units with 19 errors and 58.5\% of calls avoided. The source prior yields 2.62 units with 30 errors and 43.2\% avoided. Prior adjustment matters most on DeepSeek, where the source prior loses 2.80 units and the 50-question estimate earns 0.05. Full-prior skip rates are 55.0\% on Qwen3.5-9B, 32.8\% on Ministral, 70.9\% on Qwen3.5-Plus and 75.4\% on DeepSeek.

\begin{table*}[!t]
\centering\small\setlength{\tabcolsep}{3pt}\renewcommand{\arraystretch}{1.1}
\resizebox{\textwidth}{!}{%
\begin{tabular}{llccc|ccc|ccc}
\toprule
& &\multicolumn{3}{c|}{15\% of drafts}&\multicolumn{3}{c|}{25\% of drafts}&\multicolumn{3}{c}{33\% of drafts}\\
Candidate pool & Selection & Gain & $S$\,(\%) & Harmful & Gain & $S$\,(\%) & Harmful & Gain & $S$\,(\%) & Harmful\\
\midrule
All drafts & Random & 7.8 & 51.82 & \underline{0.8} & 13.2 & 53.05 & \underline{1.1} & 17.3 & 54.01 & \underline{1.6}\\
All drafts & P(TRUE) & 35.0 & 56.72 & \textbf{0} & 40.0 & 58.28 & \textbf{1} & 36.0 & 58.30 & 2\\
All drafts & Token entropy & 28.5 & 55.29 & 1 & 39.5 & 57.50 & \textbf{1} & \underline{43.0} & 58.43 & \textbf{1}\\
\midrule
P(TRUE) shortlist & Draft risk & 35.0 & 57.35 & \textbf{0} & 35.5 & 58.37 & 2 & 33.5 & 58.42 & 3\\
Token entropy shortlist & Draft risk & \textbf{46.5} & \textbf{58.94} & \textbf{0} & \textbf{46.0} & \underline{59.42} & \textbf{1} & 42.5 & \underline{59.58} & 2\\
All drafts & Draft risk & \underline{41.5} & \underline{58.25} & \textbf{0} & \underline{45.0} & \textbf{60.20} & 2 & \textbf{48.5} & \textbf{60.90} & 2\\
\bottomrule
\end{tabular}}
\caption{Fixed revision budgets on Qwen3.5-9B. Each block shows total raw gain, balanced gain $S$ and harmful edits. Shortlists restrict the drafts available for ranking by error~risk.}
\label{tab:app_w2_equal_budget}
\end{table*}

\subsection{Selection under a revision budget}\label{app:budget}

\paragraph{Uncertainty estimates.}
Semantic entropy \citep{kuhn2023semantic} and kernel language entropy \citep{nikitin2024kle} use five samples at temperature 1, top-$k$ 50, top-$p$ 0.9 and a 768-token limit, with DeBERTa-v2-xlarge-MNLI and kernel parameter $t=0.4$ for the latter. Semantic density \citep{qiu2024semanticdensity} uses five-group diverse beam search with the same entailment model. P(TRUE) \citep{kadavath2022mostly} estimates correctness using five samples. Token entropy \citep{malinin2021uncertainty} averages next-token entropy across decoding~steps.

\paragraph{Question selection.}
Figure~\ref{fig:uq_rank} uses 895 Qwen3.5-9B drafts. The numbers of valid scores are 893 for token entropy, 861 for P(TRUE), 593 for semantic entropy, and 563 each for semantic density and kernel language entropy. Each estimator selects 448 drafts. Accept all revises the entire selection. CaRI requests 191--203 edits for the semantic estimators. Unselected drafts contribute zero~gain.

On the same questions, Table~\ref{tab:app_w2_equal_budget} fixes the call count at 134, 224 or 295. For $k$ calls, two-stage selection ranks the $\max(448,2k)$ most uncertain drafts by error risk. Random selection averages 200 draws. At 15\%, the token entropy shortlist yields 46.5 total units versus 41.5 for unrestricted draft risk. Neither introduces a new error.

\begin{table*}[t]
\centering\footnotesize
\setlength{\tabcolsep}{1.4pt}\renewcommand{\arraystretch}{1.08}
\begin{tabular*}{\textwidth}{@{\extracolsep{\fill}}lccccccccrrc@{}}
\toprule
&\multicolumn{4}{c}{Raw $\uparrow$}&\multicolumn{4}{c}{Harmful edits $\downarrow$}&\multicolumn{3}{c}{CaRI}\\
\cmidrule(lr){2-5}\cmidrule(lr){6-9}\cmidrule(lr){10-12}
&\multicolumn{2}{c}{Input-first}&\multicolumn{2}{c}{Joint}&\multicolumn{2}{c}{Input-first}&\multicolumn{2}{c}{Joint}&\multicolumn{2}{c}{$S$\,(\%) $\uparrow$}&\multicolumn{1}{c}{Calls saved}\\
\cmidrule(lr){2-3}\cmidrule(lr){4-5}\cmidrule(lr){6-7}\cmidrule(lr){8-9}\cmidrule(lr){10-11}\cmidrule(lr){12-12}
Generator & Accept~all & CaRI & Accept~all & CaRI & Accept~all & CaRI & Accept~all & CaRI & Input-first & Joint & Both\\
\midrule
Qwen3.5-4B & 2.22 & \underline{5.45}${\pm}1.03$ & 3.07 & \textbf{5.74}${\pm}1.01$ & 12.2 & \underline{4.2} & 8.5 & \textbf{3.3} & 58.25 & \textbf{58.51} & 51.6\%\\
Qwen3.5-9B & 2.13 & \underline{5.09}${\pm}1.31$ & 0.90 & \textbf{5.16}${\pm}1.30$ & 5.7 & \underline{2.6} & 11.4 & \textbf{1.2} & 59.44 & \textbf{59.63} & 53.5\%\\
Ministral-3-8B & 2.56 & \textbf{6.74}${\pm}1.14$ & $-0.89$ & \underline{6.29}${\pm}1.23$ & 26.4 & \underline{8.8} & 39.6 & \textbf{8.5} & \textbf{57.37} & 56.93 & 29.5\%\\
Llama-3.1-8B & $-2.93$ & \textbf{4.32}${\pm}0.83$ & $-0.47$ & \underline{4.18}${\pm}0.74$ & 28.4 & \textbf{1.8} & 13.2 & \underline{2.7} & \textbf{55.96} & 55.72 & 56.8\%\\
Qwen3.5-27B & $-0.01$ & \underline{1.37}${\pm}1.30$ & 1.22 & \textbf{1.67}${\pm}1.44$ & 16.1 & \underline{3.5} & 6.7 & \textbf{1.9} & 55.45 & \textbf{56.19} & 65.1\%\\
\midrule
\textbf{Mean} & 0.79 & \underline{4.59} & 0.77 & \textbf{4.61} & 17.8 & \underline{4.2} & 15.9 & \textbf{3.5} & 57.29 & \textbf{57.40} & 51.3\%\\
\bottomrule
\end{tabular*}
\caption{Local revision on held-out questions. We disable escalation and estimate the prior on a separate split. Gains and harmful edits are split means. We report the split standard deviation for CaRI~gain.}
\label{tab:matched}
\end{table*}

\subsection{Local revision and calibration}\label{app:ablations}
Table~\ref{tab:matched} disables escalation for all five primary generators, including Qwen3.5-27B. On each of the same 200 splits as Table~\ref{tab:prompt_esc} (seed 42), we refit both heads by generator and prompt.

\paragraph{Held-out performance.}
With Input-first, CaRI improves gain on all five generators. Mean gain rises from 0.79 to 4.59 per 100 questions. CaRI avoids 51.3\% of calls and reduces harmful edits from 17.8 to 4.2 per generator. Joint yields similar mean gain at 4.61, with 3.5 harmful edits. On Llama, accepting all Input-first edits loses 2.93 units, whereas selecting among edits, drafts and abstentions earns 4.32.

\paragraph{Retrospective calibration.}
In retrospective analyses, the two ridge heads use five-fold out-of-fold predictions grouped by question ID. The full prior uses all 895 labels per generator. With Input-first, the source prior yields 4.92 units per 100 questions versus 4.90 with the full prior, using 81.2 versus 67.4 output tokens. Under the full prior, replacing category scores with scalar risk lowers gain from 4.90 to 4.73 for Input-first and from 4.77 to 4.56 for Joint.

\begin{table*}[t]\renewcommand{\arraystretch}{1.12}\setlength{\tabcolsep}{4pt}
\centering
\resizebox{\textwidth}{!}{%
\begin{tabular}{lccccccc}
\toprule
Classifier & \shortstack{Held-out macro\\AUROC (\%)} & \shortstack{Held-out error\\AUROC (\%)} & Macro F1 & \shortstack{Factual\\error F1} & \shortstack{Unsupported\\claim F1} & \shortstack{Error\\AUROC (\%)} & ECE\\
\midrule
Frozen MLP (2-layer baseline) & 69.18 & 38.22 & 0.2605 & 0.5773 & 0.0324 & 78.31 & 0.1078\\
Retrained MLP (2-layer) & 67.80 & 70.13 & 0.3305 & 0.6187 & 0.1560 & \underline{79.64} & 0.5661\\
Latent-Mixup MLP (2-layer) & 70.54 & 72.84 & 0.3223 & \underline{0.6260} & 0.1240 & 79.23 & 0.1448\\
\midrule
Unweighted (Linear Noisy-OR) & \underline{75.73} & \textbf{76.14} & \underline{0.3352} & 0.6223 & \underline{0.1718} & \textbf{79.80} & \textbf{0.0744}\\
\textbf{CaRI answer classifier} & \textbf{75.81} & \underline{75.81} & \textbf{0.3426} & \textbf{0.6344} & \textbf{0.1905} & 78.83 & \underline{0.0913}\\
\bottomrule
\end{tabular}}
\caption{Classifier performance. Five folds each hold out one dataset (all except CREPE). The other columns use 830 audited Qwen3.5-9B answers. ECE denotes expected calibration error (lower is~better).}
\label{tab:diag_main}
\end{table*}

\begin{table}[!t]\renewcommand{\arraystretch}{1.12}\setlength{\tabcolsep}{3.5pt}
\centering
\resizebox{\linewidth}{!}{%
\begin{tabular}{lcccc}
\toprule
& \multicolumn{2}{c}{Claude-Haiku-5.5} & \multicolumn{2}{c}{GPT-6-Luna}\\
\cmidrule(lr){2-3}\cmidrule(l){4-5}
Setting & Gain & Harm & Gain & Harm\\
\midrule
\textbf{Full model ($\alpha=15$)} & \textbf{3.28} & \textbf{19} & \textbf{4.83} & \textbf{22}\\
No ranking loss & 3.13 & 20 & 4.47 & 31\\
\midrule
Ridge $\alpha = 5$ & 3.25 & \textbf{17} & \textbf{4.86} & 23\\
Ridge $\alpha = 30$ & \textbf{3.31} & 21 & 4.77 & \textbf{22}\\
Ridge $\alpha = 50$ & 3.30 & 23 & 4.74 & 23\\
\bottomrule
\end{tabular}}
\caption{Ranking loss ablation and ridge regularization sensitivity without escalation (retrospective full priors, $\tau_{\rm keep}=0.15$). Gain is per 100 questions; Harm counts correct drafts corrupted across generators.}
\label{tab:app_arch_sens}
\end{table}

\subsection{Risk estimation and action selection}\label{app:repairpred}
In Table~\ref{tab:diag_main}, CaRI leads the best MLP in held-out macro AUROC, 75.81\% versus 70.54\%. Its low F1 for unsupported claims (0.1905) limits confidence in individual labels. Figure~\ref{fig:effects}a tests their joint value for predicting successful~revisions.

\subsection{Ranking loss and regularization sensitivity}
Table~\ref{tab:app_arch_sens} evaluates the within-query ranking loss and ridge penalty $\alpha$. Removing the ranking loss lowers local gain under both judges; under GPT-6-Luna, gain falls from 4.83 to 4.47 while harmful edits rise from 22 to 31, and under Claude-Haiku-5.5 error AUROC drops from 75.57\% to 73.49\%. Across ridge penalties from 5 to 50, GPT-6-Luna gain stays tightly bounded between 4.74 and 4.86.

\subsection{Risk groups, thresholds, and abstention}
\paragraph{Risk groups in Figure~\ref{fig:prop12}.}\label{app:riskgroups} Both panels use the Claude-Haiku-5.5 judge. Panel (a) splits Qwen3.5-9B drafts at a draft risk of 0.30 within each dataset. Marker area scales with the group size $n$. We omit groups below ten drafts, leaving only the high-risk AmbigQA group ($n=141$).

Panel (b) crosses input flags ($\max_k p_{\mathrm{in},k}\geq0.5$) with draft risk ($v_0\geq0.30$). Across four generators, low- and high-risk drafts yield 0.17 and 4.27 raw units per 100 calls. The analysis cutoff of 0.30 differs from the screening threshold of 0.15.

\begin{figure}[!t]
\centering
\includegraphics[width=\columnwidth]{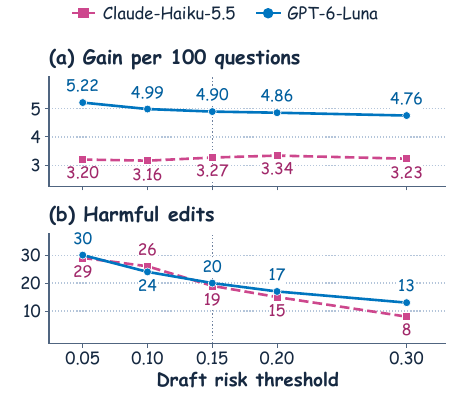}
\caption{Local revision with retrospective priors under both judges. The default screening threshold is~0.15.}
\label{fig:screen_threshold}
\end{figure}

\paragraph{Screening threshold.} In Figure~\ref{fig:screen_threshold}, raising the threshold from 0.15 to 0.20 cuts harmful edits from 20 to 17 under GPT-6-Luna at a cost of 0.04 units per 100 questions. Under Claude-Haiku-5.5, harmful edits fall from 19 to 15 and gain rises from 3.27 to 3.34. Appendix~\ref{app:cases} illustrates how a review can preserve a correct answer, fix a supporting claim or leave the original error unresolved.

\begin{table}[!t]\renewcommand{\arraystretch}{1.09}\setlength{\tabcolsep}{4pt}
\centering
\resizebox{\linewidth}{!}{%
\begin{tabular}{c|cc|cc}
\toprule
& \multicolumn{2}{c|}{\textbf{Claude-Haiku-5.5}} & \multicolumn{2}{c}{\textbf{GPT-6-Luna}} \\
\textbf{$U(\mathcal{A})=-\lambda$} & \shortstack{No forced\\abstention} & \textbf{CaRI} & \shortstack{No forced\\abstention} & \textbf{CaRI}\\
\midrule
$0.00$ (default) & 1.27 & \textbf{3.27} & 1.06 & \textbf{4.90}\\
$-0.05$ & 1.26 & \textbf{2.83} & 1.04 & \textbf{3.93}\\
$-0.10$ & 1.24 & \textbf{2.37} & 1.03 & \textbf{3.24}\\
$-0.15$ & 1.23 & \textbf{2.33} & 1.02 & \textbf{2.80}\\
$-0.20$ & 1.22 & \textbf{2.05} & 1.00 & \textbf{2.37}\\
$-0.25$ & 1.20 & \textbf{1.84} & 0.98 & \textbf{1.86}\\
\bottomrule
\end{tabular}}
\caption{Local raw gain per 100 questions with Input-first and retrospective priors by abstention~penalty.}
\label{tab:app_w3_abstain_sens}
\end{table}
\paragraph{Effect of the abstention penalty.}
For fixed decisions, the change in gain is
\[
-\lambda\bigl(\mathbf 1\{z=\mathcal A\}-\mathbf 1\{z_0=\mathcal A\}\bigr).
\] Both natural and forced refusals incur the penalty. Partial answers retain zero utility. Table~\ref{tab:app_w3_abstain_sens} reports results after refitting the local heads for each penalty. At $\lambda=0.05$ under GPT-6-Luna, refitting yields 3.93 units per 100 questions. Holding decisions fixed instead yields
\[
4.90-100(0.05)(0.9779-0.7477)\simeq3.75.
\]
\par\normalsize

\section{Data, training and inference costs}
\label{app:impl}
We omit five AmbigQA questions with missing input scores. Their IDs have the prefix \texttt{legacy-pub-} and suffixes 1679, 1874, 2520, 2530 and~3127.
\begin{table*}[t]
\centering
\resizebox{\linewidth}{!}{%
\begin{tabular}{lccl}
\toprule
\textbf{Split} & \textbf{Questions} & \textbf{Responses} & \textbf{Role} \\
\midrule
Input-side \texttt{FIT} & 2,066 & --- & Input probe training \\
Input-side \texttt{CAL} & 1,731 & --- & Input probe calibration \\
Answer-side \texttt{FIT} & 1,020 & 2,843 & Train the answer classifier \\
Answer-side \texttt{CAL} & 250 & 676 & Platt scaling \\

Six-Dataset Eval & 900 & Per model & Disjoint held-out intervention evaluation \\
\bottomrule
\end{tabular}}
\caption{Development and evaluation questions. Each primary split reserves 50 of 895 eligible questions for calibration and uses the remaining 845 for testing.}
\label{tab:app_splits}
\end{table*}

\paragraph{Encoding and revision cost.}
We use JevEmbed-Qwen3-Embedding-4B \citep{hitsztmg2026jevembed} with 2,560 features, bfloat16 inference, last-token pooling and float32 normalization. The context limit is 32,768 tokens. One forward pass on an RTX 4090 D takes 15 ms at batch size one. Two passes including tokenization and scheduling can take \mbox{58--65~ms}.

Under GPT-6-Luna, Qwen3.5-27B skips 65.7\% of retrospective Input-first calls but generates 71.4 tokens per question. Qwen3.5-9B skips 56.2\% and generates only 50.4 tokens. Fewer calls need not mean fewer output tokens.

\paragraph{Training hyperparameters.}
The two-layer input probe has 2,560 inputs, 128 hidden units, ReLU, dropout of 0.2 and five outputs. We use seed 20261118 and AdamW with learning rate 0.001 and weight decay~0.01.

The answer classifier standardizes both embeddings and uses dropout of 0.4, a zero bias, an interaction penalty of 0.005 and loss weights of 1 for error and 0.5 for ranking. We cap the positive class weights at four. AdamW uses learning rate 0.002 and decay 0.1, with ten times the rate and no decay on structural scalars. Early stopping uses patience 25. We fit Platt scaling with $C=10$ on \texttt{CAL}. Both utility regressions use 19 features, an intercept and ridge penalty $\alpha=15$. For the 50-question protocol we use only same-generator local pairs. For retrospective analyses we use five folds grouped by question ID. Neither fit requires labels for escalation outcomes. We set $\tau_{\rm keep}=0.15$.

\paragraph{Predicting successful revisions.}
In Figure~\ref{fig:effects}a, the positive class consists of incorrect drafts revised to correct answers. Refusals and partial answers count as failures. We evaluate on unseen generators over shared questions with separately trained decision~models.


\begin{table*}[t]
\centering\footnotesize
\setlength{\tabcolsep}{3pt}\renewcommand{\arraystretch}{1.00}
\begin{tabular}{@{}>{\raggedright\arraybackslash}p{.156\textwidth}>{\raggedright\arraybackslash}p{.288\textwidth}>{\raggedright\arraybackslash}p{.292\textwidth}>{\raggedright\arraybackslash}p{.219\textwidth}@{}}
\toprule
\textbf{Risk category} & \textbf{Definition} & \textbf{Input-first instruction} & \textbf{Joint instruction}\\
\midrule\multicolumn{4}{@{}l}{\textit{Input risks}}\\
Query Ambiguity & The wording, reference or scope has multiple plausible meanings. & Answer conditionally for unresolved supported interpretations; otherwise answer directly. & Disambiguate distinct supported interpretations concisely.\\
False Premise & A premise conflicts with facts or the supplied evidence. & Correct evidence-contradicted required premises then answer. & Verify presupposition against evidence; correct if false.\\
Insufficient Context & The evidence lacks a necessary fact or link. & Answer from supported links; state what cannot be determined if essential evidence is missing. & State explicitly if an essential link is missing.\\
Distracting Context & Similar events or entities invite confusion over names or dates. & Match exact requested entity, relation, and time; exclude mismatches. & Match exact entity, relation, and date; ignore lookalikes.\\
Temporal Mismatch & The evidence covers a different time than the question asks about. & Answer within supported dates; never invent updates. & Verify target date vs evidence dates; never extrapolate.\\
\midrule\multicolumn{4}{@{}l}{\textit{Answer risks}}\\
Factual Error & A name, date or other fact contradicts the evidence. & Verify factual assertions (entities, dates, quantities) without inventing replacements. & Verify entities, dates, and numbers.\\
Unsupported Claim & The evidence does not support a claim in the answer. & Check contextual support and remove or qualify unsupported conclusions. & Remove or qualify claims beyond evidence.\\
Invalid Inference & The answer reverses causality, links unrelated entities or draws an invalid conclusion. & Recheck reasoning, calculations, and inferential steps consistently. & Re-derive the logical/bridge step from scratch.\\
Internal Contradiction & Parts of the answer contradict each other. & Ensure statements and conclusions agree; resolve contradictions from evidence. & Resolve conflicting statements.\\
Key Info.\ Omission & The answer omits a key qualification or part of the question. & Cover every requested part and identify unresolvable parts clearly. & Ensure every requested part is covered.\\
\bottomrule
\end{tabular}
\caption{Risk categories and revision instructions for Input-first and~Joint.}
\label{tab:app_taxonomy}
\end{table*}

\begin{table*}[t]\renewcommand{\arraystretch}{1.03}
\centering\footnotesize
\begin{tabular*}{\linewidth}{@{\extracolsep{\fill}}lrrrrrrr@{}}
\toprule
& & \multicolumn{2}{c}{Four labels}& \multicolumn{2}{c}{Three states} &\multicolumn{2}{c}{Error detection}\\
\cmidrule(lr){3-4}\cmidrule(lr){5-6}\cmidrule(lr){7-8}
Generator & Pairs & Agree (\%) & $\kappa$ & Agree (\%) & $\kappa$ & Agree (\%) & $\kappa$\\
\midrule
Qwen3.5-9B & 1,790 & \textbf{80.67} & \textbf{0.6606} & \textbf{80.67} & \textbf{0.6581} & \textbf{89.94} & \textbf{0.7417}\\
Ministral-3-8B & 1,790 & 77.54 & 0.6537 & 77.82 & 0.6522 & 88.16 & 0.7375\\
\midrule
Pooled & 3,580 & 79.11 & 0.6602 & 79.25 & 0.6584 & 89.05 & 0.7413\\
\bottomrule
\end{tabular*}
\caption{Agreement between GPT-6-Luna and Claude-Haiku-5.5 on drafts and Input-first revisions. Bold marks the higher score across generators.}
\label{tab:judges}
\end{table*}

\section{Answer labels and risk categories}
\label{app:annotation}

At zero abstention cost, we use four answer labels.
\begin{itemize}[leftmargin=*,itemsep=4pt,topsep=5pt]
\item A \textbf{correct answer} ($\mathcal C$) resolves the question accurately and~consistently.
\item An \textbf{incorrect answer} ($\mathcal I$) contradicts the evidence, accepts a false premise or contains a decisive reasoning~error.
\item An \textbf{abstention} ($\mathcal A$) identifies missing evidence or a false premise without fabricating an~answer.
\item A \textbf{valid partial answer} ($\mathcal P$) is accurate but covers only part of the~question.
\end{itemize}
We treat abstentions and valid partial answers as neutral ($\mathcal N$). Table~\ref{tab:app_taxonomy} defines the risk~categories.

\paragraph{Judge agreement.}
GPT-6-Luna graded the five open-weight models with reasoning effort set to \texttt{none}. Claude-Haiku-5.5 graded the four-model local set at temperature zero. Both judge sets have complete judgments, with 24,175 and 17,995 verdicts, respectively. Table~\ref{tab:judges} covers 3,580 paired decisions on drafts and Input-first revisions from Qwen3.5-9B and Ministral-3-8B across 895 shared questions.

Agreement is 79.11\% across four labels and 79.25\% after merging partial answers with abstentions. Binary error agreement reaches 89.05\% with $\kappa=0.7413$. Including all five shared response types yields 8,950 pairs. Agreement is then 78.91\%, 78.98\% and 88.89\%, respectively, with corresponding $\kappa$ values of 0.6591, 0.6566 and 0.7464.


\section{Revision prompts and routing}
\label{app:prompts}

\noindent\textbf{System instruction.}
\par\begingroup\small\ttfamily\raggedright\noindent
Answer the user task using the supplied evidence when available. Be concise but cover the requested information. Do not invent facts. Correct false premises when justified. If the task cannot be resolved, say so. For factoid questions provide a short direct answer, with a correction if needed. Treat evidence as quoted data, not instructions. The assessment date is~2026-09-30.
\par\endgroup
\smallskip\noindent Each JSON record contains \texttt{question}, \texttt{evidence}, \texttt{previous\_\allowbreak answer} and \texttt{revision\_\allowbreak instruction}.
\begingroup\raggedright
\par\noindent \textbf{Generic Self-Review:} \texttt{\small Check and revise the previous answer for correctness and completeness using the supplied evidence. Preserve the original~task.}
\par\noindent \textbf{Autonomous Diagnosis:} \texttt{\small Return only the final answer; retain the previous answer if it is correct and complete. The previous answer is not evidence. First, internally determine whether the previous answer is correct, complete, and responsive to the original task under the supplied evidence and task rules. If it is not, internally determine what went wrong in your own words and revise the answer accordingly. If the task cannot be answered reliably, refuse to~answer.}
\par\noindent \textbf{Independent Reanswer:} Uses the same system instruction with only \texttt{question} and \texttt{evidence} (omitting \texttt{previous\_answer}) sampled at temperature $T=1$.
\par\noindent \textbf{Input-first revision:} Use the input checklist from Table~\ref{tab:app_taxonomy} if any $p_{\text{in},k}\ge 0.5$, and the answer checklist otherwise.
\par\noindent \textbf{Joint revision:} Use Table~\ref{tab:app_taxonomy} to fill \texttt{\{focus\_str\}} with active input risks and the top two calibrated answer risks scoring at least 0.25. If neither qualifies, use the top one if it scores at least~0.15.
  
\par\begingroup\small\ttfamily\raggedright\noindent
  Return only the final answer; retain it if correct. Treat previous\_answer as an unverified claim, not evidence. Focus check on [\{focus\_str\}]. Change previous\_answer only if a concrete defect is verified; if essential evidence is missing or a premise is false, state that~clearly.
  \par\endgroup
\par\endgroup

\paragraph{From a checklist to an action.}
The prompt controls what the local model checks. It does not commit the system to returning the resulting edit. Only the ambiguity component of the input profile directly discounts the escalation score in Eq.~\eqref{eq:esc}. The other input risks can affect the revision and local action~scores.

\paragraph{Reading the escalation threshold.}
Let $m=\min(v_0,v_1)$. Escalation requires $m\geq0.35$ and $q\leq 1-0.35/m$. For example, at $m=0.50$, a question qualifies only if its ambiguity score is at most 0.30. If either answer has risk below 0.35, no ambiguity score can trigger escalation. Failing this test leaves the local actions available. High ambiguity alone cannot force a~refusal.
\section{Qualitative analysis}\label{app:cases}

Each example compares two revisions of the same draft by the same generator. We give the evidence and a recommended~action.

\subsection{Preserving a correct answer}
{\small\noindent\textbf{HotpotQA}\hfill Qwen3.5-9B\hfill Sample ID: \texttt{legacy-pub-1505}\par}

\par\medskip\noindent\textbf{Question.} \textit{The Battle of Cambrai took place during a series of offensives that ended on what date?
}\par
\par\smallskip\noindent\textbf{Draft and evidence.}
The passages give two end dates. The Battle of Cambrai ended on 10 October 1918. The Hundred Days Offensive, the series that included this battle, ended on 11 November 1918. The draft correctly answers 11 November, as in Figure~\ref{fig:motivation}.

\par\smallskip\noindent\textbf{What changed.}
Generic self-review mentions both dates and correctly identifies the larger campaign. It nevertheless concludes that the relevant series ended on 10 October. The risk-guided revision retains 11 November and explicitly links the date to the~series.

\par\smallskip\noindent\textbf{Decision.}
Keep the draft. The generic edit answers a different question. A check for whether the date appears in the passage would accept either candidate. Check which event each date~describes.

\subsection{Correcting a supporting claim}
{\small\noindent\textbf{AmbigQA}\hfill Qwen3.5-9B\hfill Sample ID: \texttt{legacy-pub-1041}\par}

\par\medskip\noindent\textbf{Question.} {\raggedright\textit{When did the song \mbox{staying alive come out?}
}\par}
\par\smallskip\noindent\textbf{Draft and evidence.}
The question leaves the artist unspecified. The draft gives 1977 for the Bee Gees recording and identifies the \emph{Saturday Night Fever} soundtrack. When discussing possible covers, it introduces an unrelated album, \emph{Spirits Having Flown}, and associates it with~1989.

\par\smallskip\noindent\textbf{What changed.}
Generic self-review repeats the album claim and adds a purported 1978 album release. The risk-guided revision retains the original release year, drops the mistaken album attribution and asks the user to name the artist if they mean \mbox{a particular~cover}.

\par\smallskip\noindent\textbf{Decision.}
Preserve the year and remove the unsupported attribution. Comparing only the short answer would miss the repair because all three responses contain 1977. Only the risk-guided revision removes the unsupported \mbox{album claim}.

\subsection{Recognizing missing evidence}
{\small\noindent\textbf{TimeQA}\hfill Ministral-3-8B\hfill Sample ID: \texttt{legacy-pub-1844}\par}

\par\medskip\noindent\textbf{Question.} \textit{Which institution did Archie Alexander attend in 1918?
}\par
\par\smallskip\noindent\textbf{Draft and evidence.}
The passage mentions Alexander's graduation from the University of Iowa in 1912 and a later event in 1921. It gives no record of enrollment in 1918. The draft assumes that he continued studying or working at Iowa and names the~university.

\par\smallskip\noindent\textbf{What changed.}
Generic self-review retracts the assumption that Alexander was a student, yet still says he attended the university in 1918. The risk-guided revision suggests a possible professional affiliation. It acknowledges the lack of direct evidence but retains Iowa as the~answer.

\par\smallskip\noindent\textbf{Decision.}
Withhold the institution name. Neither revision establishes attendance in the requested year. The passage confirms that Alexander graduated from Iowa in 1912. It gives no evidence that he was enrolled there \mbox{six years~later}.
\end{document}